\documentclass[11pt]{article}

\title{Nearly Optimal Online PCA with Linear Memory}
\newlength{\affilwidth}
\author{%
\settowidth{\affilwidth}{Technion -- Israel Institute of Technology}%
\begin{tabular}[t]{c@{\hspace{2em}}c}
\makebox[0.8\affilwidth]{Gon Buzaglo} & Dan Garber\\
Princeton University & Technion -- Israel Institute of Technology\\[1.2em]
Elad Hazan & Ohad Shamir\\
Princeton University & University of Toronto \& Vector Institute\\
Google DeepMind & Weizmann Institute of Science
\end{tabular}}
\date{December 12, 2026}

\usepackage[margin=1in]{geometry}
\usepackage[T1]{fontenc}
\usepackage{lmodern}
\usepackage{amsfonts,amsmath,amssymb,amsthm,mathtools}
\usepackage{microtype}
\usepackage{xcolor}
\definecolor{linkblue}{RGB}{0,70,140}
\usepackage[round,comma]{natbib}
\usepackage{hyperref}
\hypersetup{
  colorlinks = true,
  urlcolor   = linkblue,
  linkcolor  = linkblue,
  citecolor  = linkblue,
  pdftitle   = {Nearly Optimal Online PCA with Linear Memory},
  pdfauthor  = {Gon Buzaglo, Dan Garber, Elad Hazan, Ohad Shamir},
}
\usepackage{algorithm}
\usepackage[noend]{algpseudocode}
\makeatletter
\def\theHALG@line{\thealgorithm.\arabic{ALG@line}}
\makeatother
\usepackage{enumitem}
\usepackage[nameinlink,capitalise,noabbrev]{cleveref}
\usepackage{aliascnt}

\allowdisplaybreaks[1]
\setlist[itemize]{leftmargin=*,topsep=3pt,itemsep=2pt}
\setlist[enumerate]{leftmargin=*,topsep=3pt,itemsep=2pt}

\newtheorem{theorem}{Theorem}
\newaliascnt{proposition}{theorem}

\aliascntresetthe{proposition}
\newaliascnt{lemma}{theorem}
\newtheorem{lemma}[lemma]{Lemma}
\aliascntresetthe{lemma}
\newaliascnt{fact}{theorem}
\newtheorem{fact}[fact]{Fact}
\aliascntresetthe{fact}
\newaliascnt{corollary}{theorem}

\aliascntresetthe{corollary}

\newcommand{\R}{\mathbb{R}}
\newcommand{\C}{\mathbb{C}}
\newcommand{\E}{\mathbb{E}}
\newcommand{\Prb}{\mathbb{P}}
\newcommand{\Sph}{\mathbb{S}}

\newcommand{\bx}{\mathbf{x}}
\newcommand{\bw}{\mathbf{w}}

\newcommand{\bu}{\mathbf{u}}
\newcommand{\bv}{\mathbf{v}}
\newcommand{\bz}{\mathbf{z}}

\newcommand{\by}{\mathbf{y}}

\newcommand{\Unif}{\operatorname{Unif}}
\newcommand{\Regret}{\operatorname{Regret}}

\DeclareMathOperator{\tr}{tr}

\DeclareMathOperator{\orth}{orth}
\newcommand{\tp}{^{\mathsf T}}
\newcommand{\bxi}{\boldsymbol{\xi}}

\newcommand{\dd}{\,\mathrm d}

\begin{document}
\maketitle

\begin{abstract}
We study online principal component analysis against an oblivious adversary,
with memory linear in the dimension. Optimal $O(\sqrt{T\log n})$ regret has so
far required storing an $n\times n$ matrix. In contrast, Oja's algorithm requires storing only a
single vector, but is known to fail with a fixed step size.
We show that Oja's algorithm with a single random
step size, drawn once at initialization from a heavy-tailed distribution,
achieves $O(\sqrt{T\log n\log T})$ expected regret, and we extend this result
to high probability and to online $k$-PCA. This is the first nearly optimal regret guarantee for online
PCA with linear memory, at no extra computational cost. The analysis extends the regret potential to complex step sizes
and applies Jensen's formula.
\end{abstract}

\section{Introduction}
\label{sec:intro}

The question we consider is whether online principal component analysis admits nearly optimal regret using memory linear in the dimension. In online PCA, on each round $t\in[T]$ the learner plays a unit vector $\bz_t\in\R^n$, an adversary reveals a gain matrix $0\preceq A_t\preceq I$, and the learner receives the reward $\bz_t\tp A_t\bz_t$. As usual in online learning, the learner competes with the best fixed direction in hindsight, which here is the top eigenvector of $\sum_{t=1}^TA_t$.

The reward is not concave in $\bz_t$, and the standard approach lifts the problem to density matrices, on which the reward is linear. Matrix multiplicative weights then achieves the optimal $O(\sqrt{T\log n})$ regret, and extends to online $k$-PCA with spectral-bounded or trace-bounded gains \citep{tsuda2005matrix,warmuth2008randomized,nie2016}, but it stores an $n\times n$ matrix. Faster variants \citep{garber2015online,allen2017follow,carmon2019rank} avoid full eigendecompositions, but still operate on the cumulative gain matrix, which may be dense even when every gain has rank one. In stochastic PCA, by contrast, linear memory suffices, which raises the question of whether the same holds against an adversary.

Oja's algorithm \citep{oja1982simplified} is the natural candidate. It stores a single vector and updates it by
\[
    \bz_{t+1}\propto(I+\mu_tA_t)\bz_t\,,
\]
using one matrix-vector product per round. Its convergence in streaming PCA is well understood \citep{mitliagkas2013memory,balsubramani2013fast,shamir2016pca,jain2016streaming,allen2017first,huang2021streaming}, and it achieves nearly optimal regret for i.i.d.\ gains \citep{allen2017follow}. \citet{garber2019regret} and \citet{garber2020random} also give linear-memory regret guarantees for adversarially perturbed stochastic gains and for gains in random order under an eigengap assumption, respectively. Against an adversary that observes the iterate, however, Oja's algorithm fails trivially, since the adversary can reward only directions orthogonal to it. For an oblivious adversary, which fixes the gains before the learner draws its randomness, \citet{GARBER2025eigenvalue} related Oja's algorithm to multiplicative weights \citep{littlestone1994weighted,freund1997decision} and proved sublinear regret when the best direction in hindsight is a common eigenvector of the gains. The same work asked whether Oja's algorithm can guarantee sublinear regret in general, and conjectured that no deterministic fixed step size suffices, and concurrent work recently confirmed this conjecture \citep{zheng2026linear}. Thus, for general oblivious gains, no prior algorithm achieves nearly optimal regret with linear memory.

\paragraph{Our results.} We close this gap up to a logarithmic factor. We run Oja's algorithm with a single step size $\mu=\eta/U$, where we sample $U\sim\Unif(0,1)$ once at initialization. We show that, for a universal constant $C>0$, this algorithm satisfies (\Cref{alg:oblivious,thm:oblivious-upper})
\[
    \E\Regret_T\le C\sqrt{T\log n\log T}
\]
for every oblivious sequence of gains $0\preceq A_t\preceq I$. The algorithm stores one vector and one scalar and uses one matrix-vector product per round, and extends to online $k$-PCA (\Cref{thm:k-pca,thm:k-pca-trace}). We also show that running $O(\log T\log(2/\delta))$ copies of this algorithm with independent random base parameters $\eta$, and selecting among them with Hedge \citep{freund1997decision}, achieves with probability at least $1-\delta$ (\Cref{alg:ensemble,thm:hp-main})
\[
    \Regret_T\le C\sqrt{T(\log n\log T+\log(1/\delta))}.
\]

\paragraph{Techniques.} We follow the potential argument of \citet{GARBER2025eigenvalue}, which bounds the regret by relating the matrix product $F(a)=(I+aA_T)\cdots(I+aA_1)$ to the rewards of the learner and of the comparator. While the bound for the learner is standard, the bound for the comparator holds at every fixed step when the best direction in hindsight is a common eigenvector of the gains. Our main lemma shows that, in general, it holds on average over larger steps (\Cref{lem:decreasing-average}). To prove it, we consider rational functions of the form $h(\zeta)=\bu\tp F(\zeta)\bv/(1+\zeta)^T$. Boundedness of $h$ on the positive real axis alone would give little control, since such a function can still be tiny at most steps. The key observation is that $h$ stays bounded by one even at complex steps $\zeta$ with $\operatorname{Re}\zeta\ge0$ (\Cref{lem:complex-bound}), a much more restrictive property. A classical formula of Jensen \citep{jensen1899nouvel} implies that the scaled log modulus $\log|h(a)|/a$ is bounded above by its average over the larger steps $a/U$ (\Cref{lem:log-averaging}). For $a=\eta$, this gives the bound for the comparator on average over the step $\mu=\eta/U$, which explains the step-size law in \Cref{alg:oblivious}.

Since regret can be negative, a bound in expectation does not imply a bound with high probability. \Cref{lem:decreasing-average} also implies that the bound for the comparator holds on a large set of steps (\Cref{lem:hp-good-steps}), although which steps depends on the gains. Copies of \Cref{alg:oblivious} with random base parameters therefore find such a step with high probability, and Hedge follows it.

\section{Problem setting}
\label{sec:preliminaries}

\paragraph{Online PCA.}
On each round $t\in[T]$, the learner chooses a unit vector $\bz_t\in\Sph^{n-1}$ before observing the gain $0\preceq A_t\preceq I$ and receives reward $\bz_t\tp A_t\bz_t$. The regret with respect to the best fixed unit vector in hindsight is
\[
    \Regret_T
    =\lambda_1\!\left(\sum_{t=1}^T A_t\right)
    -\sum_{t=1}^T\bz_t\tp A_t\bz_t\,.
\]
\paragraph{Oblivious adversary.} Throughout, the adversary fixes the sequence $A_1,\ldots,A_T$ before the first round, independently of all randomness of the learner. We bound expected regret and regret with probability at least $1-\delta$ over the learner's randomness.

\paragraph{Oracle and memory model.}
After playing $\bz_t$, the learner may compute $A_t\by$ for any $\by\in\R^n$ at unit oracle cost. We measure memory by the number of real numbers stored between rounds.

\paragraph{Notation.}
We use boldface letters for vectors, e.g., $\bx\in\R^n$. We write $[m]=\{1,\ldots,m\}$, $\Sph^{n-1}=\{\bz\in\R^n:\|\bz\|=1\}$, and $\|\cdot\|$ for the Euclidean norm of a vector or the operator norm of a matrix. We order the eigenvalues of a symmetric matrix $A$ as $\lambda_1(A)\ge\cdots\ge\lambda_n(A)$. All logarithms are natural, and $\widetilde O$ suppresses logarithmic factors.

\section{Algorithms and results}
\label{sec:oblivious}
\Cref{alg:oblivious} runs Oja's algorithm from a uniformly random unit vector, with step size $\mu=\eta/U$ for $U$ uniform on $(0,1)$. It samples $\mu$ once and uses it in every round.

\begin{algorithm}[H]
\caption{Randomized Oja}
\label{alg:oblivious}
\begin{algorithmic}[1]
\State \textbf{Input:} dimension $n$, horizon $T$, base parameter $0<\eta\le1$
\State Sample $\bz_1\sim\Unif(\Sph^{n-1})$ and $U\sim\Unif(0,1)$ independently, and set $\mu\gets\eta/U$
\For{$t=1,\ldots,T$}
    \State Play $\bz_t$ and query $A_t\bz_t$
    \State $\bw_{t+1}\gets\bz_t+\mu A_t\bz_t$
    \State $\bz_{t+1}\gets\bw_{t+1}/\|\bw_{t+1}\|$
\EndFor
\end{algorithmic}
\end{algorithm}

\begin{theorem}
\label{thm:oblivious-upper}
Let $n,T\ge2$ and $\eta_T=\min\{1,\sqrt{(2+\log n)/(T(1+\log T))}\}$. There is a universal constant $C>0$ such that, for every oblivious sequence $0\preceq A_t\preceq I$, \Cref{alg:oblivious} with $\eta=\eta_T$ satisfies
\[
    \E\Regret_T\le C\sqrt{T\log n\log T}\,.
\]
\end{theorem}

The step $\mu=\eta/U$ is heavy-tailed, which costs the $\sqrt{\log T}$ factor relative to the optimal rate. We explain the choice of this law in \Cref{sec:analysis}.

\subsection{High-probability regret}
\label{sec:hp-results}

\Cref{thm:oblivious-upper} bounds the regret only in expectation. To obtain a bound with high probability, \Cref{alg:ensemble} runs $m$ independent copies of \Cref{alg:oblivious} and uses Hedge \citep{freund1997decision,cesa2006prediction} to choose which copy to play on each round. Each copy has its own base parameter, drawn log-uniformly from $[\eta,1]$, and all copies are updated on every round. Which steps are good depends on the gains, so the copies try base parameters at all scales between $\eta$ and $1$, and Hedge follows the best copy. We explain this choice in \Cref{sec:analysis}.

\begin{algorithm}[H]
\caption{Oja ensemble}
\label{alg:ensemble}
\begin{algorithmic}[1]
\State \textbf{Input:} dimension $n$, horizon $T$, number of copies $m\ge2$, base parameter $0<\eta<1$
\State For each $i\in[m]$, sample $\bz_1^{(i)}\sim\Unif(\Sph^{n-1})$ and $U_i,V_i\sim\Unif(0,1)$ independently, and set $\mu_i\gets\eta^{V_i}/U_i$ and $g_i\gets0$
\State $\alpha\gets\sqrt{8\log m/T}$
\For{$t=1,\ldots,T$}
    \State Sample $I_t\in[m]$ with $\Prb\{I_t=i\}\propto\exp(\alpha g_i)$ and play $\bz_t^{(I_t)}$
    \For{$i=1,\ldots,m$}
        \State Query $A_t\bz_t^{(i)}$ and set $g_i\gets g_i+(\bz_t^{(i)})\tp A_t\bz_t^{(i)}$
        \State $\bz_{t+1}^{(i)}\gets(\bz_t^{(i)}+\mu_iA_t\bz_t^{(i)})/\|\bz_t^{(i)}+\mu_iA_t\bz_t^{(i)}\|$
    \EndFor
\EndFor
\end{algorithmic}
\end{algorithm}

\begin{theorem}
\label{thm:hp-main}
Let $n,T\ge2$, $\delta\in(0,1)$ and $\eta=\min\{1/10,\sqrt{(2+\log n)/(T(1+\log T))}\}$. There are universal constants $c,C>0$ such that, for every oblivious sequence $0\preceq A_t\preceq I$, \Cref{alg:ensemble} with $m=\lceil c\log T\log(2/\delta)\rceil$ satisfies, with probability at least $1-\delta$,
\[
    \Regret_T\le C\sqrt{T(\log n\log T+\log(1/\delta))}\,.
\]
\end{theorem}

\subsection{Online \texorpdfstring{$k$}{k}-PCA}
\label{sec:k-extension}

In online $k$-PCA \citep{warmuth2008randomized,nie2016}, the learner plays $k$ orthonormal vectors on each round, written as the columns of $W_t\in\R^{n\times k}$ with $W_t\tp W_t=I_k$. The reward is $\tr(W_t\tp A_tW_t)$ and the regret is
\[
    \Regret_{T,k}
    =\sum_{j=1}^k\lambda_j\!\left(\sum_{t=1}^T A_t\right)
     -\sum_{t=1}^T\tr(W_t\tp A_tW_t)\,.
\]
\Cref{alg:oblivious-k} uses the same step-size law as in the vector case. Here $\mathcal W_{n,k}$ denotes the set of $n\times k$ matrices with orthonormal columns, and $\orth$ orthonormalizes the columns of its argument, which takes $O(nk^2)$ arithmetic operations with standard methods \citep[see, e.g.,][]{golub2013matrix}. The algorithm stores $O(nk)$ numbers and uses $k$ matrix-vector products per round. As in \citet{nie2016}, we distinguish spectral-bounded and trace-bounded gains.

\begin{algorithm}[H]
\caption{Randomized Oja for online $k$-PCA}
\label{alg:oblivious-k}
\begin{algorithmic}[1]
\State \textbf{Input:} dimension $n$, rank $1\le k\le n$, horizon $T$, base parameter $0<\eta\le1$
\State Sample $W_1\sim\Unif(\mathcal W_{n,k})$ and $U\sim\Unif(0,1)$ independently, and set $\mu\gets\eta/U$
\For{$t=1,\ldots,T$}
    \State Play $W_t$ and query $A_tW_t$
    \State $W_{t+1}\gets\orth(W_t+\mu A_tW_t)$
\EndFor
\end{algorithmic}
\end{algorithm}

\begin{theorem}
\label{thm:k-pca}
Let $T\ge2$, $1\le k\le n$, and
$\eta=\min\{1,\sqrt{(1+\log(n/k))/(T(1+\log T))}\}$.
There is a universal constant $C>0$ such that, for every oblivious
sequence $0\preceq A_t\preceq I$, \Cref{alg:oblivious-k} satisfies
\[
    \E\Regret_{T,k}\le Ck\sqrt{T(1+\log(n/k))(1+\log T)}\,.
\]
\end{theorem}

\begin{theorem}
\label{thm:k-pca-trace}
Let $T\ge2$, $1\le k\le n$, and
$\eta=\min\{1,\sqrt{k(1+\log(n/k))/(T(1+\log T))}\}$.
There is a universal constant $C>0$ such that, for every oblivious
sequence $A_t\succeq0$ with $\tr(A_t)\le1$, \Cref{alg:oblivious-k} satisfies
\[
    \E\Regret_{T,k}\le C\sqrt{kT(1+\log(n/k))(1+\log T)}\,.
\]
\end{theorem}

\section{Analysis}
\label{sec:analysis}

The proof of \Cref{thm:oblivious-upper} has three steps. First, the potential argument of \citet{GARBER2025eigenvalue} bounds the regret of Oja's algorithm with a fixed step $a$ in terms of the growth of the matrix product of the steps (\Cref{lem:hp-one-copy}). Second, we extend $F$ to complex steps and show that, after normalization, it is bounded by one for $\operatorname{Re}\zeta\ge0$ (\Cref{lem:complex-bound}). Third, we derive from Jensen's formula an inequality for bounded functions (\Cref{lem:log-averaging}), which shows that the growth of the product is controlled on average over larger steps (\Cref{lem:decreasing-average}). The proof of \Cref{thm:hp-main} uses the same average to show that good steps occupy a constant length on the logarithmic scale (\Cref{lem:hp-good-steps}). We give all proofs in \Cref{sec:proofs}.

\subsection{The potential argument}

For a step $a\ge0$, let $F(a)=(I+aA_T)\cdots(I+aA_1)$. Each iterate $\bz_{t+1}$ of Oja's algorithm with step $a$ is the normalization of $(I+aA_t)\cdots(I+aA_1)\bz_1$, so the logarithms of the normalization factors add up to $\log\|F(a)\bz_1\|$. Each factor is at most $1+a$, and its logarithm is approximately $a$ times the reward of the learner. We measure how far $F(a)$ falls short of its largest possible growth by
\[
    \phi(a)=\frac{T\log(1+a)-\log\|F(a)\|}{a}
\]
for $a>0$, and we set $\phi(0)=T-\lambda_1(\sum_tA_t)$. Every singular value of $I+aA_t$ lies in $[1,1+a]$, so $0\le\phi(a)\le T$. Since $F(a)\tp F(a)=I+2a\sum_tA_t+O(a^2)$, the function $\phi$ is continuous on $[0,\infty)$.

\begin{lemma}
\label{lem:hp-one-copy}
For every $a>0$ and every unit vector $\bz_1$, Oja's algorithm with step $a$ started at $\bz_1$ satisfies
\[
    \Regret_T\le
    \phi(a)-\phi(0)+T\min\{a,1\}+\frac{\log\|F(a)\|-\log\|F(a)\bz_1\|}{a}\,.
\]
\end{lemma}

The last term is the loss in growth due to the initial vector. The following standard bound shows that a random initialization loses only $O(\log n)$.

\begin{lemma}
\label{lem:random-initialization}
For any fixed nonzero matrix $M\in\R^{n\times n}$ and $\bz\sim\Unif(\Sph^{n-1})$,
\[
    \log\|M\|\le\E_\bz\log\|M\bz\|+1+\frac12\log n\,.
\]
\end{lemma}

The last two terms in \Cref{lem:hp-one-copy} are balanced by a step of order $\sqrt{\log n/T}$, and the first term is the difficulty. If the best direction in hindsight is a common eigenvector of the gains, then $\phi(a)\le\phi(0)$ for every $a$, which is the case analyzed by \citet{GARBER2025eigenvalue}. For noncommuting gains, $\phi(a)$ can exceed $\phi(0)$ on a range of steps. We show that an average of $\phi$ over larger steps nevertheless does not increase.

\subsection{Complex steps}
\label{sec:complex-steps}

For $a>0$, let
\[
    \bar\phi(a)=\E_{U\sim\Unif(0,1)}\phi(a/U)\,.
\]
To compare $\bar\phi(a)$ with $\phi(a)$, we extend $F$ to complex steps $\zeta$ and normalize it by its largest possible growth. Throughout, we use the convention $\log 0=-\infty$.

\begin{lemma}
\label{lem:complex-bound}
For fixed $0\preceq A_t\preceq I$ and any fixed unit vectors $\bu,\bv$, the rational function $h(\zeta)=\bu\tp F(\zeta)\bv/(1+\zeta)^T$ satisfies $|h(\zeta)|\le1$ for every $\zeta\in\C$ with $\operatorname{Re}\zeta\ge0$, and $\log|h(a)|\le-a\,\phi(a)$ for every $a>0$.
\end{lemma}

If $\bu,\bv$ are top left and right singular vectors of $F(a)$, then equality holds at $a$. Thus $\bar\phi(a)\le\phi(a)$ follows from the next lemma, which compares the value of a bounded function at a step $a$ with its values at the larger steps $a/U$.

\begin{lemma}
\label{lem:log-averaging}
Let $h$ be a nonzero rational function with $|h(\zeta)|\le1$ for every $\zeta\in\C$ with $\operatorname{Re}\zeta\ge0$. For every $a>0$ and $U\sim\Unif(0,1)$,
\[
    \frac{\log|h(a)|}{a}
    \le\E_U\frac{\log|h(a/U)|}{a/U}\,.
\]
\end{lemma}

\begin{lemma}
\label{lem:decreasing-average}
For every $a>0$, we have $\bar\phi(a)\le\phi(a)$. Consequently, $\bar\phi$ is nonincreasing on $(0,\infty)$, and $0\le\bar\phi(a)\le\phi(0)$ for every $a>0$.
\end{lemma}

\Cref{thm:oblivious-upper} follows, since $\E\phi(\eta/U)=\bar\phi(\eta)\le\phi(0)$, so the first term in \Cref{lem:hp-one-copy} is nonpositive in expectation over the step of \Cref{alg:oblivious}. This explains the law of the step.

\subsection{Jensen's formula}

We prove \Cref{lem:log-averaging} using the following consequence of Jensen's formula \citep{jensen1899nouvel}.

\begin{fact}
\label{fact:jensen}
Let $f$ be analytic in a neighborhood of $\{z\in\C:|z|\le r\}$. Then
\[
    \log|f(0)|\le\frac1{2\pi}\int_0^{2\pi}\log|f(re^{i\theta})|\dd\theta\,.
\]
\end{fact}

For a function bounded by one, the fact bounds $\log|f|$ at the center of the disk by its average over the circle. We map the disk into the right half-plane, so that the center goes to $a$, and the circle goes to the imaginary axis, where $\log|h|\le0$, and to the ray $[b,\infty)$ for some $b>a$. Averaging the resulting inequality over $b$ gives the law of $a/U$ in \Cref{lem:log-averaging}.

\subsection{High-probability regret}

\Cref{lem:decreasing-average} controls $\phi$ only on average over the random step, which is not enough for a bound with high probability. We now show that many steps are good individually. Differentiating $\bar\phi$ gives
\[
    \phi(a)=\bar\phi(a)-a\bar\phi'(a)\,.
\]
Here $a\bar\phi'(a)$ is the derivative of $\bar\phi$ with respect to $\log a$, so it is natural to measure sets of steps by the length of their logarithms. At every step where $\phi$ exceeds its average $\bar\phi$, the average decreases, at a rate proportional to the excess. Since the average is at most $\phi(0)$ and never becomes negative, it cannot decrease quickly over a long range of $\log a$. Consequently, $\phi$ is small on a set of steps whose logarithms have length at least a constant, out of length $\log(1/\eta)$ for all steps between $\eta$ and $1$.

\begin{lemma}
\label{lem:hp-good-steps}
Let $\ell>0$ and $0<\eta\le e^{-\ell}/2$, let $R=4e^\ell\eta T\log(e/\eta)$, and let $U,V\sim\Unif(0,1)$ be independent. Then the step $\mu=\eta^V/U$ satisfies
\[
    \Prb\{\phi(\mu)+T\mu\le\phi(0)+R\}\ge\frac{\ell-1}{\log(1/\eta)}\,.
\]
\end{lemma}

By \Cref{lem:hp-one-copy}, a copy whose step satisfies this inequality and whose initial vector is good has regret at most $R+(2+\log n)/\eta$. \Cref{thm:hp-main} then follows from the independence of the copies and the regret bound of Hedge.

This explains the random base parameters in \Cref{alg:ensemble}. Which steps are good depends on the gains, and they may lie far above $\eta$. The expected-regret analysis chooses a small base parameter $\eta$, but a single copy with this base parameter rarely reaches much larger steps. A base parameter whose logarithm is uniform on $[\log\eta,0]$ lands in any set of logarithmic length $\ell$ with probability $\ell/\log(1/\eta)$, wherever the set is. In contrast, a base parameter that is uniform on $[\eta,1]$ rarely lands near $\eta$. Dividing by $U$ shifts the logarithm of the step by an exponential random variable, which costs only one unit of logarithmic length in \Cref{lem:hp-good-steps}.

\subsection{Extension to \texorpdfstring{$k$}{k}-PCA}

\Cref{thm:k-pca,thm:k-pca-trace} follow the same route, with determinants in place of norms and with the product of the top $k$ singular values in place of the operator norm. Let $q(\zeta)=\prod_t\prod_{j=1}^k(1+\zeta\lambda_j(A_t))$. For $X,Y\in\R^{n\times k}$ with orthonormal columns, the function $\det(X\tp F(\zeta)Y)/q(\zeta)$ is again bounded by one for $\operatorname{Re}\zeta\ge0$, so \Cref{lem:log-averaging} applies as in the vector case. We give the details in \Cref{sec:k-proofs}.

\section{Proofs}
\label{sec:proofs}

\begin{proof}[Proof of \Cref{lem:hp-one-copy}]
Suppose first that $a\le1$, and write $r_t=\bz_t\tp A_t\bz_t$. By the update of Oja's algorithm, $(I+a A_t)\bz_t=\|(I+a A_t)\bz_t\|\bz_{t+1}$. Applying this identity repeatedly and using $\|\bz_{T+1}\|=1$ gives $\log\|F(a)\bz_1\|=\sum_t\log\|(I+a A_t)\bz_t\|$. Since $A_t^2\preceq A_t$ and $r_t\in[0,1]$, we have
\[
    \log\|(I+a A_t)\bz_t\|
    \le\frac12\log\bigl(1+(2a+a^2)r_t\bigr)
    \le a r_t+\frac{a^2}2\,.
\]
Summing over $t$ gives $\sum_tr_t\ge\log\|F(a)\bz_1\|/a-Ta/2$. By the definition of $\phi$, we have $\log\|F(a)\|=T\log(1+a)-a\phi(a)$. Using also $\log(1+a)\ge a-a^2/2$ and $\lambda_1(\sum_tA_t)=T-\phi(0)$, we obtain
\[
    \Regret_T\le\phi(a)-\phi(0)+Ta+\frac{\log\|F(a)\|-\log\|F(a)\bz_1\|}{a}\,.
\]
For $a>1$, the claim follows from $\Regret_T\le\lambda_1(\sum_tA_t)=T-\phi(0)$, since $\phi\ge0$ and $\|F(a)\bz_1\|\le\|F(a)\|$.
\end{proof}

\begin{proof}[Proof of \Cref{lem:random-initialization}]
Write $\bz=\bxi/\|\bxi\|$ with $\bxi\sim N(0,I_n)$, and let $\bv$ be a unit top right singular vector of $M$. By the singular value decomposition, $\|M\bxi\|\ge\|M\|\,|\bv\tp\bxi|$, so
\[
    \log\|M\bz\|\ge\log\|M\|+\log|\bv\tp\bxi|-\log\|\bxi\|\,.
\]
The variable $\gamma=\bv\tp\bxi$ is standard Gaussian, and $\Prb\{|\gamma|\le e^{-s}\}\le\sqrt{2/\pi}\,e^{-s}\le e^{-s}$ for $s\ge0$. Hence
\[
    \E\log|\gamma|\ge-\int_0^\infty\Prb\{\log|\gamma|\le-s\}\dd s\ge-1\,.
\]
By Jensen's inequality, $\E\log\|\bxi\|=\frac12\E\log\|\bxi\|^2\le\frac12\log n$. Taking expectations in the first display proves the lemma.
\end{proof}

\begin{proof}[Proof of \Cref{lem:complex-bound}]
For $\operatorname{Re}\zeta\ge0$ and $\lambda\in[0,1]$,
\[
    |1+\zeta|^2-|1+\lambda\zeta|^2
    =2(1-\lambda)\operatorname{Re}\zeta+(1-\lambda^2)|\zeta|^2\ge0\,.
\]
By the spectral theorem, each matrix $(I+\zeta A_t)/(1+\zeta)$ therefore has operator norm at most one, so $|h(\zeta)|\le1$. For $a>0$, we have $|h(a)|\le\|F(a)\|/(1+a)^T$, which gives $\log|h(a)|\le-a\,\phi(a)$.
\end{proof}

\begin{proof}[Proof of \Cref{lem:log-averaging}]
If $h(a)=0$, the claim is immediate, so assume $h(a)\ne0$. We first derive an inequality at $a$ from \Cref{fact:jensen}, and then average it to obtain the law of $a/U$.

\emph{From the disk to the half-plane.} Let $g$ be analytic in $\{\operatorname{Re}w>0\}$, continuous on $\{\operatorname{Re}w\ge0\}\cup\{\infty\}$, and bounded by one. We claim that for every $p>0$,
\begin{equation}
    \log|g(p)|\le\frac1\pi\int_{-\infty}^{\infty}\frac{p}{p^2+y^2}\log|g(iy)|\dd y\,.
    \label{eq:half-plane-jensen}
\end{equation}
Let $f(z)=g(p(1+z)/(1-z))$. Then $f$ is analytic for $|z|<1$ and continuous for $|z|\le1$, with $f(0)=g(p)$ and $|f|\le1$. By \Cref{fact:jensen} with $r<1$, the average of $-\log|f(re^{i\theta})|\ge0$ over $\theta$ is at most $-\log|f(0)|$. Letting $r\to1$, Fatou's lemma shows that the same holds for $r=1$. For $z=e^{i\theta}$, we have $p(1+z)/(1-z)=iy$ with $y=p\cot(\theta/2)$, and $\mathrm d\theta/(2\pi)=p\,|\mathrm dy|/(\pi(p^2+y^2))$. This proves \eqref{eq:half-plane-jensen}.

\emph{An inequality at $a$.} Fix $b>a$, and let $p=a/\sqrt{b^2-a^2}$. For $\operatorname{Re}w>0$, let
\[
    \chi(w)=b\,(1+w^{-2})^{-1/2}
\]
with the principal square root. For such $w$, the number $1+w^{-2}$ is not a nonpositive real number, so $\chi$ is analytic with $\operatorname{Re}\chi(w)>0$, and $\chi(p)=a$. The map $\chi$ extends continuously to $\{\operatorname{Re}w\ge0\}\cup\{\infty\}$. For real $y$ with $|y|<1$, the value $\chi(iy)=iby/\sqrt{1-y^2}$ is imaginary. For $|y|>1$, we have $\chi(iy)=b|y|/\sqrt{y^2-1}\ge b$. Moreover, $\chi(\pm i)=\infty$ and $\chi(\infty)=b$. A rational function bounded on the closed right half-plane has no poles there and a finite limit at infinity, so $g=h\circ\chi$ satisfies the assumptions of \eqref{eq:half-plane-jensen}. The part of the integral over $|y|<1$ is nonpositive, since $|h|\le1$, and we discard it. By symmetry in $y$,
\[
    \log|h(a)|
    \le\frac2\pi\int_1^\infty\frac{p}{p^2+y^2}
       \log\left|h\!\left(\frac{by}{\sqrt{y^2-1}}\right)\right|\dd y\,.
\]
Substitute $y=\sqrt{1+(1+p^2)\cot^2\theta}$ for $\theta\in(0,\pi/2)$, and let $s=by/\sqrt{y^2-1}$. Since $1+p^2=b^2/(b^2-a^2)$ and $\sqrt{y^2-1}=\sqrt{1+p^2}\cot\theta$, we have $s^2=b^2+(b^2-a^2)\tan^2\theta$ and
\[
    \frac{p\,|\mathrm dy|}{p^2+y^2}=\frac{p\cot\theta}{y}\,\mathrm d\theta=\frac as\,\mathrm d\theta\,.
\]
Hence, for $\Theta\sim\Unif(0,\pi/2)$ and $H=\sqrt{b^2+(b^2-a^2)\tan^2\Theta}$,
\[
    \frac{\log|h(a)|}{a}\le\E_\Theta\frac{\log|h(H)|}{H}\,.
\]

\emph{Averaging over $b$.} Let $V\sim\Unif(0,1)$ be independent of $\Theta$, and let $b=a/\sqrt{1-V}$. Then $H^2=a^2(1+V/((1-V)\cos^2\Theta))$. For $s>a$, let $c=s^2/a^2-1$. Conditioning on $\Theta$ and substituting $x=\tan\theta$,
\[
    \Prb\{H>s\}
    =\frac2\pi\int_0^{\pi/2}\frac{\mathrm d\theta}{1+c\cos^2\theta}
    =\frac1{\sqrt{1+c}}=\frac as\,.
\]
Thus $H$ has the law of $a/U$, and averaging the previous inequality over $V$ proves the lemma. The interchanges of integrals are justified by Tonelli's theorem, since $-\log|h|\ge0$.
\end{proof}

\begin{proof}[Proof of \Cref{lem:decreasing-average}]
Fix $a>0$, let $\bu,\bv$ be unit top left and right singular vectors of $F(a)$, and let $h$ be as in \Cref{lem:complex-bound}. Then $h(a)=\|F(a)\|/(1+a)^T>0$, so $\log|h(a)|=-a\,\phi(a)$. By \Cref{lem:log-averaging,lem:complex-bound},
\[
    -\phi(a)=\frac{\log|h(a)|}{a}
    \le\E_U\frac{\log|h(a/U)|}{a/U}
    \le-\E_U\phi(a/U)=-\bar\phi(a)\,.
\]
Since $\phi$ is continuous and bounded, differentiating $\bar\phi(a)=a\int_a^\infty\phi(s)s^{-2}\dd s$, which follows from the change of variables $s=a/U$, gives $a\bar\phi'(a)=\bar\phi(a)-\phi(a)\le0$. For $0<s<a$, it follows that $\bar\phi(a)\le\bar\phi(s)\le\phi(s)$, and letting $s\to0$ gives $\bar\phi(a)\le\phi(0)$. Finally, $\bar\phi\ge0$ since $\phi\ge0$.
\end{proof}

\begin{proof}[Proof of \Cref{thm:oblivious-upper}]
For $\mu=\eta/U$, \Cref{lem:decreasing-average} gives $\E\phi(\mu)=\bar\phi(\eta)\le\phi(0)$. Moreover, $\E[1/\mu]=1/(2\eta)$, and for $\eta\le1$,
\[
    \E\min\{\mu,1\}
    =\int_0^1\Prb\{\mu>u\}\dd u
    =\eta+\int_\eta^1\frac\eta u\dd u
    =\eta\log\frac e\eta\,.
\]
Taking expectations in \Cref{lem:hp-one-copy} and applying \Cref{lem:random-initialization} conditionally on $\mu$ gives
\[
    \E\Regret_T\le\frac{2+\log n}{4\eta}
       +T\eta\log\frac e\eta\,.
\]
If $\eta_T<1$, then $\eta_T\ge1/T$ and $\log(e/\eta_T)\le1+\log T$, so the right-hand side is at most $2\sqrt{T(2+\log n)(1+\log T)}$. If $\eta_T=1$, then $2+\log n\ge T(1+\log T)$, and the claim follows from $\Regret_T\le T$.
\end{proof}

\subsection{Proofs for high-probability regret}
\label{sec:hp-proofs}

\begin{proof}[Proof of \Cref{lem:hp-good-steps}]
Let $L=\log(1/\eta)$, let $G=\{a\in[\eta,1]:\phi(a)+Ta\le\phi(0)+R\}$, and let $\gamma=\int_G\mathrm da/a$. We first show that $\gamma\ge\ell$. For $a\in[\eta,1]$, let
\[
    H(a)=\phi(0)+R-\bar\phi(a)+Ta\log(a/\eta)\,.
\]
By \Cref{lem:decreasing-average}, $H$ is nondecreasing with $H(\eta)\ge R$ and $H(1)\le R+T(1+L)$. The identity $\phi=\bar\phi-a\bar\phi'$ gives
\[
    aH'(a)-H(a)=\phi(a)+Ta-\phi(0)-R\,,
\]
so $a\notin G$ if and only if $aH'(a)/H(a)>1$. Let $a=\eta^W$ with $W\sim\Unif(0,1)$, so that $\Prb\{a\in G\}=\gamma/L$. Since $aH'(a)/H(a)\ge0$, Markov's inequality gives
\[
    1-\frac\gamma L=\Prb\left\{\frac{aH'(a)}{H(a)}>1\right\}
    \le\E\frac{aH'(a)}{H(a)}
    =\frac{\log H(1)-\log H(\eta)}{L}
    \le\frac1L\log\left(1+\frac{T(1+L)}{R}\right).
\]
Since $R=4e^\ell\eta T(1+L)$ and $\eta\le e^{-\ell}/2$, we have $1+T(1+L)/R\le e^{-\ell}/\eta$, and hence $\gamma\ge\ell$.

It remains to bound the probability that $\mu\in G$. Condition on $U$, and let $S=\log(1/U)$. Then $\log\mu$ is uniform on $[S-L,S]$, an interval of length $L$ that contains every point of $[-L,0]$ except those below $S-L$. Since $\log G\subseteq[-L,0]$ has length $\gamma$, it follows that $\Prb\{\mu\in G\mid U\}\ge(\gamma-S)/L$. Since $S$ is a standard exponential random variable, $\E S=1$, so $\Prb\{\mu\in G\}\ge(\gamma-1)/L\ge(\ell-1)/L$. Finally, every $\mu\in G$ satisfies $\phi(\mu)+T\mu\le\phi(0)+R$.
\end{proof}

\begin{proof}[Proof of \Cref{thm:hp-main}]
Let $L=\log(1/\eta)$ and $\ell=1+2L\log(2/\delta)/m$. We show that, with probability at least $1-\delta$, \Cref{alg:ensemble} satisfies
\begin{equation}
    \Regret_T
    \le4e^{\ell}\eta T(1+L)
       +\frac{2+\log n}{\eta}
       +\sqrt{T\log(2m/\delta)}\,.
    \label{eq:hp-general}
\end{equation}
If $2e^{\ell}\eta>1$, the first term exceeds $T\ge\Regret_T$. Otherwise, by \Cref{lem:hp-good-steps}, the step $\mu$ of each copy satisfies $\phi(\mu)+T\mu\le\phi(0)+R$ with probability at least $(\ell-1)/L$, where $R=4e^\ell\eta T(1+L)$. Conditionally on the step $\mu$, \Cref{lem:random-initialization} and Markov's inequality give $\log\|F(\mu)\|-\log\|F(\mu)\bz_1\|\le2+\log n$ with probability at least $1/2$. When both events hold, \Cref{lem:hp-one-copy} and $\mu\ge\eta$ give
\[
    \Regret_T
    \le4e^\ell\eta T(1+L)+\frac{2+\log n}{\eta}\,.
\]
Thus each copy satisfies this bound with probability at least $(\ell-1)/(2L)=\log(2/\delta)/m$. The copies are independent, since the gains are oblivious, so some copy satisfies it with probability at least $1-\delta/2$.

Let $r_{t,i}=(\bz_t^{(i)})\tp A_t\bz_t^{(i)}$, and let $p_{t,i}$ be the probability that Hedge samples $I_t=i$. We decompose
\[
    \Regret_T
    =\Bigl(\lambda_1\Bigl(\sum_tA_t\Bigr)-\max_i\sum_t r_{t,i}\Bigr)
    +\Bigl(\max_i\sum_t r_{t,i}-\sum_{t,i}p_{t,i}r_{t,i}\Bigr)
    +\sum_t\Bigl(\sum_i p_{t,i}r_{t,i}-r_{t,I_t}\Bigr)\,.
\]
The first term is the regret of the best copy, which we bounded above. The second term is at most $\log m/\alpha+\alpha T/8=\sqrt{(T/2)\log m}$ by the regret bound of Hedge \citep{cesa2006prediction}. Conditionally on the initial vectors and steps of the copies, the rewards $r_{t,i}$ and the probabilities $p_{t,i}$ are fixed, so the summands of the third term are independent, have mean zero, and lie in intervals of length at most one. By Hoeffding's inequality, the third term is at most $\sqrt{(T/2)\log(2/\delta)}$ with probability at least $1-\delta/2$. A union bound and $\sqrt{x/2}+\sqrt{y/2}\le\sqrt{x+y}$ give \eqref{eq:hp-general}.

It remains to substitute the parameters. If $\eta=1/10$, then $2+\log n\ge T(1+\log T)/100$, and the claim follows from $\Regret_T\le T$. Otherwise $\eta\ge1/T$, so $L\le\log T$. For $c\ge4$, we have $\ell\le3/2$, and the first two terms of \eqref{eq:hp-general} are at most $19\sqrt{T(2+\log n)(1+\log T)}$. Since $\log m=O(\log T+\log(2/\delta))$, the last term is at most $C\sqrt{T(\log T+\log(1/\delta))}$.
\end{proof}

\subsection{Proofs for online \texorpdfstring{$k$}{k}-PCA}
\label{sec:k-proofs}

Let $\rho=k$ for spectral-bounded gains and $\rho=1$ for trace-bounded gains. In both cases $0\preceq A_t\preceq I$ and $\sum_{j=1}^k\lambda_j(A_t)\le\rho$ for every $t$. For $M\in\C^{n\times n}$, let $\sigma_1(M)\ge\sigma_2(M)\ge\cdots$ be its singular values. By the singular value decomposition, $\prod_{j=1}^k\sigma_j(M)=\max_{W^*W=I_k}\det(W^*M^*MW)^{1/2}$, and $|\det(X^*MY)|\le\prod_{j=1}^k\sigma_j(M)$ for $X,Y\in\C^{n\times k}$ with orthonormal columns. Writing $NW=QP$ with $Q^*Q=I_k$, we have
\[
    \det(W^*N^*M^*MNW)^{1/2}
    \le\prod_{j=1}^k\sigma_j(M)|\det P|
    \le\prod_{j=1}^k\sigma_j(M)\prod_{j=1}^k\sigma_j(N)\,,
\]
so $\prod_{j=1}^k\sigma_j(MN)\le\prod_{j=1}^k\sigma_j(M)\prod_{j=1}^k\sigma_j(N)$.

We first prove the analog of \Cref{lem:random-initialization}. For a fixed real matrix $M$ of rank at least $k$ and $W\sim\Unif(\mathcal W_{n,k})$, we show that
\[
    \E\frac12\log\det(W\tp M\tp MW)
    \ge\log\prod_{j=1}^k\sigma_j(M)-\frac32k\left(1+\log\frac nk\right).
\]
Let $X$ contain the top $k$ right singular vectors of $M$. Projecting onto the top $k$ left singular vectors gives $\det(W\tp M\tp MW)^{1/2}\ge\prod_{j=1}^k\sigma_j(M)|\det(X\tp W)|$. Generate $W$ by the QR decomposition $Z=WP$ of a standard Gaussian $n\times k$ matrix $Z$. The squared diagonal entries of $P$ are distributed as sums of $n,n-1,\ldots,n-k+1$ independent squared standard Gaussians, and the corresponding numbers for the $k\times k$ Gaussian matrix $X\tp Z$ are $k,k-1,\ldots,1$. For a sum $S$ of $j$ such squares, the arithmetic--geometric mean inequality, the bound $\E\log|\gamma|\ge-1$ from the proof of \Cref{lem:random-initialization}, and Jensen's inequality give $\log j-2\le\E\log S\le\log j$. Since $\det(X\tp Z)=\det(X\tp W)\det P$, we obtain
\[
    \E\log|\det(X\tp W)|
    \ge\frac12\sum_{j=1}^k(\log j-2)
       -\frac12\sum_{j=n-k+1}^n\log j
    =-k-\frac12\log\binom nk\,,
\]
and the claim follows from $\binom nk\le(en/k)^k$.

Next, we prove the analog of \Cref{lem:decreasing-average}. Let $q(a)=\prod_t\prod_{j=1}^k(1+a\lambda_j(A_t))$. For $a>0$, let
\[
    \phi_k(a)=\frac{\log q(a)-\log\prod_{j=1}^k\sigma_j(F(a))}{a}\,,
\]
and let $\phi_k(0)=\sum_t\sum_{j=1}^k\lambda_j(A_t)-\sum_{j=1}^k\lambda_j(\sum_tA_t)$. Submultiplicativity gives $\prod_{j=1}^k\sigma_j(F(a))\le q(a)$, and $\prod_{j=1}^k\sigma_j(F(a))\ge1$, so $0\le\phi_k(a)\le\log q(a)/a\le\rho T$. Since $F(a)\tp F(a)=I+2a\sum_tA_t+O(a^2)$, the function $\phi_k$ is continuous on $[0,\infty)$. For $\operatorname{Re}\zeta\ge0$, the function $\lambda\mapsto|1+\zeta\lambda|$ is nondecreasing for $\lambda\ge0$, so the top $k$ singular values of $I+\zeta A_t$ are $|1+\zeta\lambda_j(A_t)|$ for $j\in[k]$. Hence, for $X,Y\in\C^{n\times k}$ with orthonormal columns,
\[
    \left|\frac{\det(X^*F(\zeta)Y)}{q(\zeta)}\right|
    \le\frac{\prod_t\prod_{j=1}^k\sigma_j(I+\zeta A_t)}{|q(\zeta)|}=1\,.
\]
Choosing $X,Y$ as top singular frames of $F(a)$ and following the proof of \Cref{lem:decreasing-average}, we obtain $\E_U\phi_k(a/U)\le\phi_k(0)$ for every $a>0$.

Finally, we prove the analog of \Cref{lem:hp-one-copy}. Let $a\in(0,1]$ and let $W_1$ be an initial frame. The inequality $\log\det(I+J)\le\tr J$ for $J\succeq0$ gives
\[
    \frac12\log\det(W\tp(I+aA)^2W)
    \le a\tr(W\tp AW)+\frac{a^2}{2}\sum_{j=1}^k\lambda_j(A)\,.
\]
Writing $(I+aA_t)W_t=W_{t+1}P_t$, the logarithms of the volumes telescope, so
\[
    \frac12\log\det(W_1\tp F(a)\tp F(a)W_1)
    =\sum_t\log|\det P_t|
    \le a\sum_t\tr(W_t\tp A_tW_t)+\frac{a^2\rho T}{2}\,.
\]
Together with $\log q(a)\ge a\sum_t\sum_{j=1}^k\lambda_j(A_t)-a^2\rho T/2$, this gives
\[
    \Regret_{T,k}
    \le\phi_k(a)-\phi_k(0)+\rho Ta
       +\frac{\log\prod_{j=1}^k\sigma_j(F(a))-\frac12\log\det(W_1\tp F(a)\tp F(a)W_1)}{a}\,.
\]
For $a>1$, the same bound with $\rho T$ in place of $\rho Ta$ follows from $\Regret_{T,k}\le\rho T-\phi_k(0)$.

\begin{proof}[Proof of \Cref{thm:k-pca,thm:k-pca-trace}]
Let $\mu=\eta/U$. Then $\E\phi_k(\mu)\le\phi_k(0)$, and the last term of the one-step bound has conditional expectation at most $\frac{3k}{2\mu}(1+\log(n/k))$ given $\mu$. As in the proof of \Cref{thm:oblivious-upper},
\[
    \E\Regret_{T,k}
    \le\frac{3k(1+\log(n/k))}{4\eta}+\rho T\eta\log\frac e\eta\,.
\]
If $\eta<1$, then $\eta\ge1/T$ and $\log(e/\eta)\le1+\log T$, so $\E\Regret_{T,k}\le2\sqrt{\rho kT(1+\log(n/k))(1+\log T)}$. This is the claimed bound, with $\rho=k$ in \Cref{thm:k-pca} and $\rho=1$ in \Cref{thm:k-pca-trace}. If $\eta=1$, the claim follows from $\Regret_{T,k}\le\rho T$.
\end{proof}

\section{Discussion}
\label{sec:discussion}

We showed that Oja's algorithm with a single random step size achieves nearly optimal expected regret in oblivious online PCA with linear memory, and that Hedge over logarithmically many such runs achieves nearly optimal regret with high probability. The main open directions are adaptive adversaries and bandit feedback. In particular, for oblivious gains of rank at most $r$, it is open whether a linear-memory algorithm can attain the $\widetilde O(r\sqrt{nT})$ regret of \citet{blanchard2026bandit}. It also remains open to remove the logarithmic factors, in the regret and, for the high-probability guarantee, in the memory.

\begin{samepage}
\section*{Use of AI}
This project began in July 2026 with a note on lower bounds for Oja's
algorithm generated by GPT-5.5 Pro. Throughout the project, we made
extensive use of GPT-5.5 Pro, GPT-5.6 Sol, GPT-6
Astra and Sol, and GPT-6.2 to explore research directions, develop
algorithms and proofs, search for counterexamples, and write and revise
the manuscript. We also used Claude Opus~5.5
and Claude Fable~5.2 to edit the manuscript. Claude Fable~5.2 discovered the
high-probability extension, and GPT-6 Astra and Claude Opus~5.5 simplified
its analysis.

\end{samepage}

\bibliographystyle{plainnat}
\bibliography{references}

\end{document}